# Hybrid-Recast: Converting Qwen3 to a GQA–Mamba2 Hybrid

TECHNICAL REPORT

**Chaoquan Lin, Peixiang Tan, Yihua Yu, Meiqing Zhang**
China Merchants Bank Architecture Management Team
{linchaoquan1, tanpx, kevinyu2025, zhangmq}@cmbchina.com

## Abstract

Hybrid-Recast converts a pretrained Transformer into a hybrid attention and state-space model. Starting from Qwen3-8B, we replace grouped-query attention (GQA) with Mamba2 in 17 of its 36 decoder layers and retain GQA in the other 19. We transfer pretrained weights and train the resulting Qwen3-Hybrid-Mamba2-8B model in four stages to recover performance after conversion.

The four stages use approximately 15 billion tokens in total, equivalent to 0.042% of the 36 trillion pretraining tokens reported for Qwen3. The hybrid model scores 93.48 on GSM8K and 90.70 on MMLU-Redux under our evaluation protocol, retaining 97.5% and 97.7% of the corresponding Qwen3-8B scores.

Including the fixed Mamba2 states, the hybrid model requires 35.0% less cache memory per request at 1,024 cached tokens and 45.7% less at 8,192, calculated from BF16 tensor sizes. We also reduce communication during distillation by transferring teacher hidden states and applying the teacher’s output projection on the student side. At the same global batch size and sequence length, this change reduces the measured time per distillation step from 394.8 s to 9.3 s.

**Model repositories:**
https://huggingface.co/CMBTech/CMB-Qwen3-Hybrid-Mamba2-8B
https://modelscope.cn/models/CMBTech/CMB-Qwen3-Hybrid-Mamba2-8B

## 1 Introduction

Long prompts and extended reasoning traces both increase the memory required for autoregressive decoding. A Transformer caches keys and values for earlier tokens so that each new query can attend to them. Grouped-query attention (GQA), as used in Qwen3-8B [5], reduces this cost by sharing key and value heads across query heads [1]. Even with GQA, the key–value (KV) cache grows with sequence length, the number of active requests, and the number of attention layers.

Mamba2 summarizes sequence history in a fixed-size recurrent state. At fixed model dimensions, its sequence-mixing computation scales linearly with sequence length [2]. A hybrid decoder can therefore retain attention in selected layers while using recurrent states elsewhere. Prior studies of Mamba2 hybrids [7] and Jamba [8] show that attention and state-space layers can coexist in a language model. This raises a practical question for an existing Transformer: how much cache memory can we save while retaining its benchmark performance?

Training a hybrid model from scratch requires substantial data and compute. Starting from a pretrained Transformer lets us reuse much of that investment. The Mamba in the Llama [3] and MOHAWK [6] explored Transformer conversion through weight reuse and distillation. The challenge is that attention retrieves individual past representations, whereas a recurrent layer must encode the history it needs in its state. After conversion, the model must learn to use the new layers and recover its ability to follow instructions, including when it conditions on its own earlier responses.

We introduce Hybrid-Recast, a four-stage method for converting a pretrained Transformer into a GQA–Mamba2 hybrid with a limited additional training budget. We apply it to Qwen3-8B, retaining its decoder backbone and transferring compatible weights into the new Mamba2 layers. The resulting model, Qwen3-Hybrid-Mamba2-8B, combines 19 GQA layers with 17 Mamba2 layers (Figure 1).

Each stage addresses a different part of the conversion. Continued pretraining (CPT) adapts the new layers to text. Offline knowledge distillation (KD) trains the student to match the teacher’s predictions on reference responses. Supervised fine-tuning (SFT) progresses from shorter to longer reasoning examples. Finally, on-policy distillation (OPD) gives the student feedback from the teacher on prefixes it generates itself [4]. To make full-vocabulary supervision more efficient across devices, we transfer the teacher’s hidden states and compute its output projection on the student side.

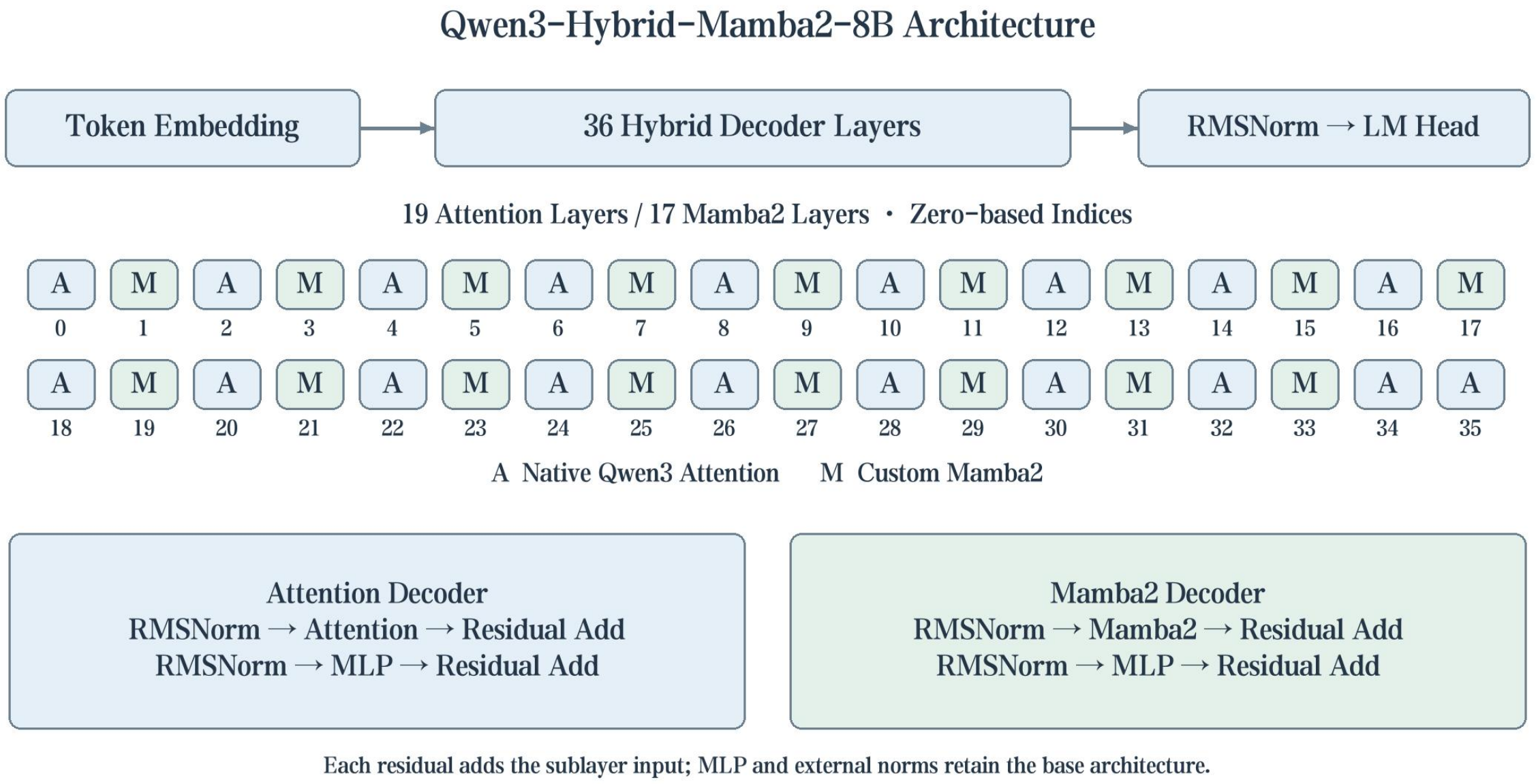

Figure 1. Qwen3-Hybrid-Mamba2-8B architecture and decoder blocks.

We report three main results.

- **Data-efficient model conversion.** We convert Qwen3-8B using approximately 15 billion additional training tokens across four stages, or 0.042% of the reported Qwen3 pretraining token count. This comparison measures data use alone.
- **Lower inference cache requirements.** Including the fixed Mamba2 states, the hybrid model uses 35.0% less cache memory at 1,024 cached tokens per request and 45.7% less at 8,192. The savings begin above 265 cached tokens (Section 6.2).
- **Recovery of benchmark performance.** The hybrid model scores 93.48 on GSM8K and 90.70 on MMLU-Redux, retaining 97.5% and 97.7% of the respective Qwen3-8B scores under the same evaluation protocol.

# 2 Related Work and Design Choices

## 2.1 Hybrid Architectures

GQA reduces the number of KV heads [1, 5], while Mamba2 replaces the growing KV cache with recurrent state [2]. Waleffe et al. compared Transformers, Mamba2 models, and hybrids trained on the same data [7]. Jamba interleaves attention and Mamba layers and uses a mixture of experts in selected layers [8]. We retain GQA in part of the decoder so that those layers can still attend directly to earlier tokens. Replacing the remaining attention modules reduces the number of layers that cache keys and values.

### 2.2 Weight Reuse and Staged Training

The Mamba in the Llama reuses attention projection weights to initialize replacement modules and distills the resulting hybrid model [3]. MOHAWK aligns sequence-mixing matrices, hidden states, and model outputs in successive distillation stages [6]. We likewise start from a pretrained checkpoint. For Qwen3-8B, we combine weight transfer with CPT, offline KD, length-ordered SFT, and OPD.

### 2.3 Combining Offline and Online Distillation

Distillation can use teacher predictions on reference sequences or on sequences sampled by the student [4]. We use both, with the original Qwen3-8B as the teacher. Offline KD provides a fixed reference prefix at each response position. OPD later exposes the teacher to prefixes the student actually produces, including prefixes that diverge from the reference answer.

## 3 Model Architecture and Weight Transfer

### 3.1 GQA—Mamba2 Hybrid Architecture

Qwen3-8B has 36 decoder layers, each with 32 query heads and 8 KV heads. Using zero-based indexing, we retain GQA in the even-numbered layers from 0 through 34 and in layer 35. We replace attention with Mamba2 in the other 17 layers (Figure 1).

In each GQA layer, four query heads share one KV head. In each Mamba2 layer, a recurrent state summarizes sequence history and a causal convolution captures local context. Only the sequence mixer changes. The surrounding normalization, residual connections, and feed-forward network retain the original decoder structure.

The final two layers both retain attention. We did not vary the placement or number of replacement layers. The retained GQA layers use the original rotary position embeddings (RoPE) and query–key normalization. The Mamba2 layers add no explicit positional embeddings. We did not separately test length extrapolation. Sections 5.1 and 6.2 give the dimensions and memory requirements of the fixed-size Mamba2 states.

During prefill, GQA caches keys and values for the prompt, while Mamba2 computes the state at the final prompt position. At each subsequent decoding step, GQA appends one key and value per KV head, while Mamba2 updates its existing state. Figure 2 compares the two mixers individually. The hybrid decoder maintains both kinds of state, so its total cache is the sum derived in Section 6.2.

At fixed model dimensions and batch size, full attention has quadratic sequence-mixing cost in the input length. The hybrid decoder retains this term wherever it uses GQA. Its cache savings arise from storing historical keys and values in fewer layers.

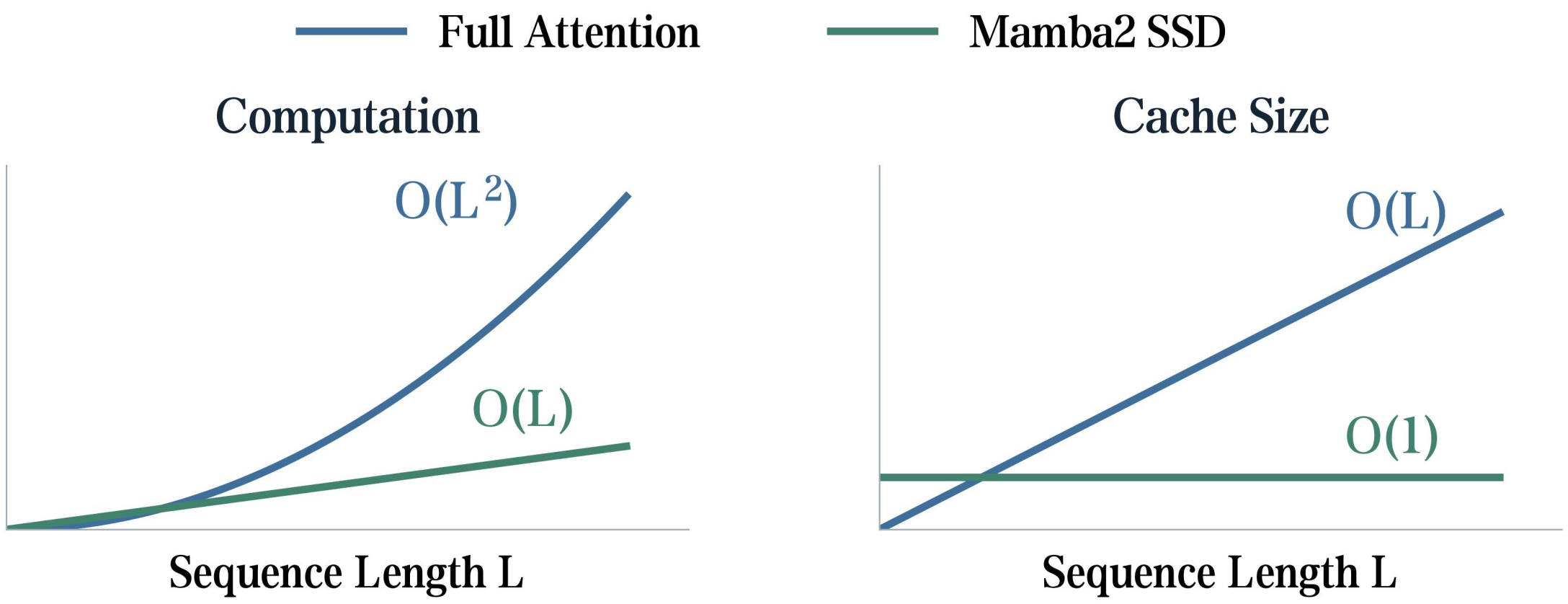

Figure 2. Sequence-mixing cost and decoding cache size as functions of sequence length.

## 3.2 Pretrained Weight Transfer

We retain the weights of all 19 surviving attention modules, the feed-forward and normalization layers throughout the decoder, and the embedding and output projections. We initialize compatible parts of each new Mamba2 mixer from the corresponding attention projections. Training adapts the remaining parameters, including those governing convolution, state-space dynamics, and gating. Section 4 describes how we train the model after initialization.

# 4 Four-Stage Training

## 4.1 Training Overview

Figure 3 shows the training sequence, and Table 1 lists the inputs and objectives. CPT uses next-token targets from the corpus, and SFT uses reference answers. Offline KD and OPD use the teacher’s next-token distributions, conditioned on reference prefixes and student-generated prefixes, respectively. Both sampling regimes fall within generalized knowledge distillation (GKD) [4]. In the experimental tables, the original run label “GKD” denotes the offline KD stage. The original Qwen3-8B provides supervision directly, without a separate reward model.

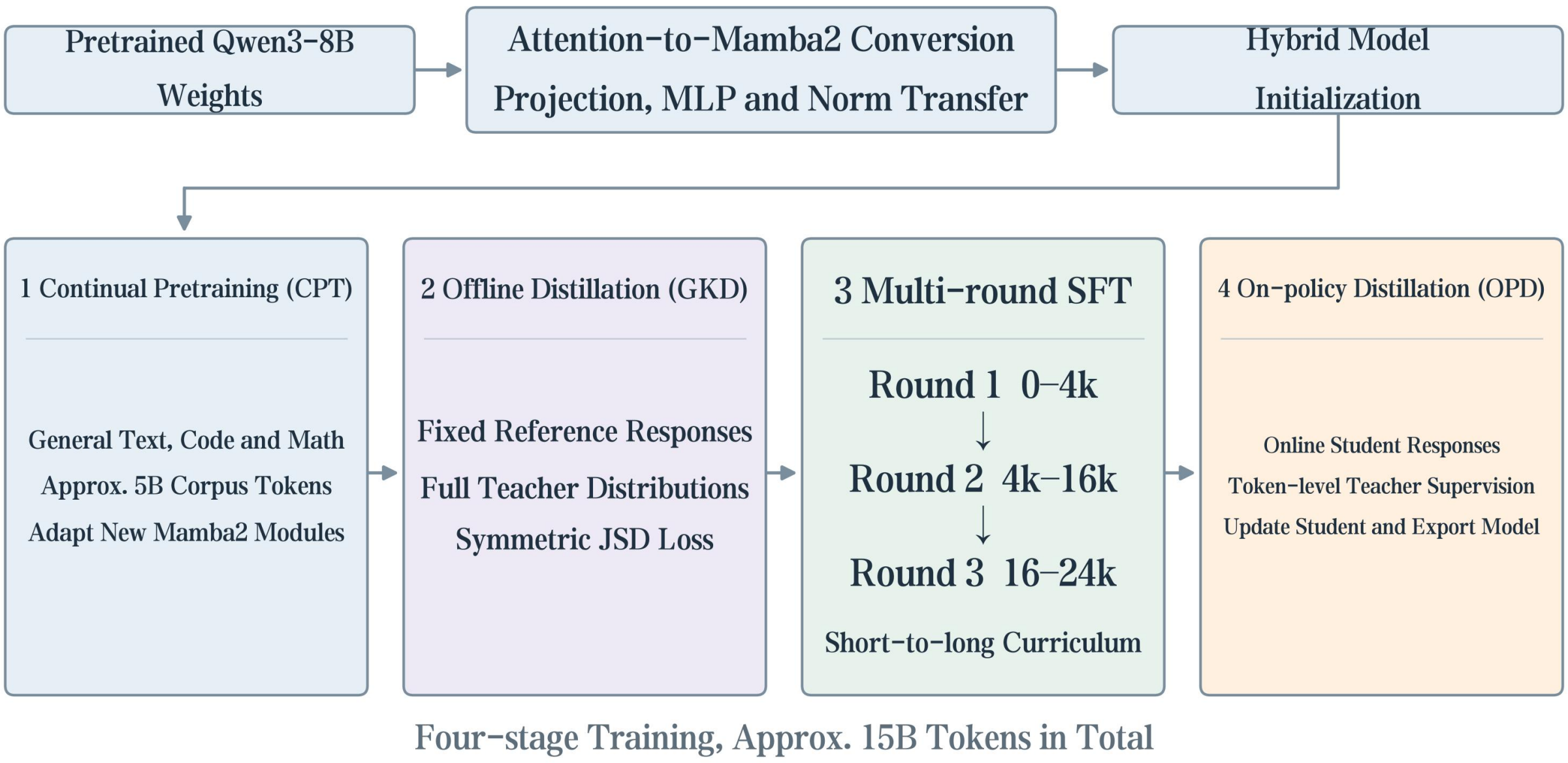

Figure 3. Four-stage Hybrid-Recast training pipeline.

Table 1. Training stages, supervision signals and objectives.

| Stage | Training Inputs and Supervision | Purpose |
| --- | --- | --- |
| CPT | Approx. 5B corpus tokens<br>Autoregressive language modeling | Adapt new Mamba2 modules |
| Offline GKD | Fixed prompts and reference responses<br>Token-level teacher distributions | Transfer pretrained knowledge |
| Multi-round SFT | Reasoning samples grouped by length<br>Cross-entropy on valid response tokens | Restore instruction following and reasoning |
| OPD | Online student responses<br>Token-level teacher distributions | Cover student-generated trajectories |

### 4.2 Training on Reference and Student-Generated Responses

Let P and Q denote the next-token distributions of the frozen teacher and the trainable student, respectively, conditioned on the same prefix. We compare these distributions at valid response positions and backpropagate the loss through the student. The teacher assigns probabilities to alternatives across the vocabulary, providing information beyond the observed next token.

The choice of response determines the context in which we query the teacher. Offline KD uses prefixes from a fixed reference answer. OPD uses prefixes sampled by the current student. In either case, the teacher and student distributions must correspond to the same prefix, token position, and vocabulary indices.

During CPT, autoregressive language modeling on a mixed corpus adapts the new Mamba2 modules. Offline KD then uses the instructions and reference responses supplied by the dataset.

For offline KD, we use the symmetric Jensen–Shannon divergence (JSD), with $\beta = 0.5$, between the teacher and student distributions over the full vocabulary.

During SFT, we compute cross-entropy on response tokens and mask prompt and padding positions. For examples with extended reasoning, the supervised response includes both the reasoning steps and the final answer. Figure 6 shows the distribution of examples by sequence length. The number of training tokens also depends on example length and the number of passes through the data.

During OPD, the student samples a response and the frozen teacher scores each prefix of that response (Figure 4). As the student changes, so do the contexts on which it receives supervision.

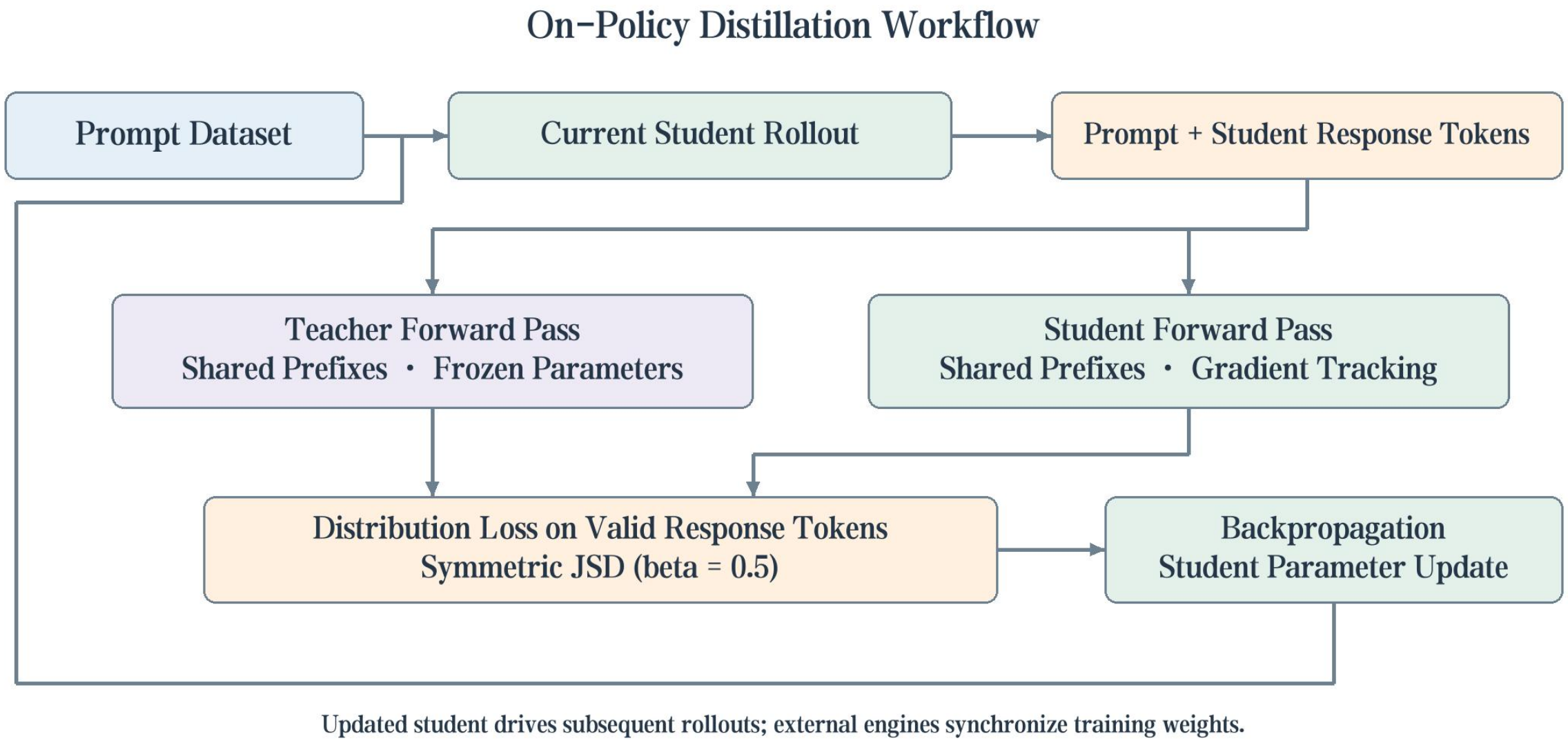

Figure 4. On-policy distillation with shared response prefixes.

Both offline KD and our main OPD run use $\beta = 0.5$. For a general weight $\beta$, the mixture is $M\beta = \beta P + (1 - \beta)Q$, and the weighted divergence is $\beta\, KL(P \parallel M\beta) + (1 - \beta)\, KL(Q \parallel M\beta)$. At $\beta = 0.5$, P and Q contribute equally, giving the symmetric JSD below. We aggregate the loss only over valid response tokens. The same definition applies to all three values of $\beta$ in Table 11.

$$M = (P + Q) / 2$$

$$JSD(P, Q) = 0.5\, KL(P \,||\, M) + 0.5\, KL(Q \,||\, M)$$

Because the loss compares output distributions, the teacher and student can use different sequence mixers. The teacher remains frozen, and gradients flow through the student’s predicted distribution.

### 4.3 Distillation via Hidden-State Transfer

When the teacher and student run on separate devices, transferring full logits requires sending one value per vocabulary entry at every token position. We instead transmit the hidden states that feed the teacher’s output projection.

On the student side, we apply a copy of the teacher’s output projection to reconstruct its full logits. This reduces the last dimension of the transmitted tensor from vocabulary size to hidden size while retaining full-vocabulary supervision.

Reconstruction requires the output projection from the same teacher checkpoint and hidden states taken at the point expected by that projection, including final normalization where applicable. The teacher and student must also agree on vocabulary indices, response positions, and loss masks. Table 12 uses “Qwen3-30B” as recorded in the experiment logs. Each teacher requires its own projection and hidden dimension, so the payload ratio calculated for Qwen3-8B in Section 5.4 applies only to that teacher.

## 5 Implementation Details

### 5.1 Model Configuration

Table 2. Key architecture and state dimensions.

| Parameter | Value |
| --- | --- |
| Decoder layers | 36 |
| Attention / Mamba2 layers | 19 / 17 |
| Hidden size / MLP intermediate size | 4,096 / 12,288 |
| Query heads / KV heads / head dimension | 32 / 8 / 128 |
| Mamba2 inner dimension / x-B dimension | 4,096 / 1,024 |
| Mamba2 state heads / head dimension / state size | 32 / 128 / 128 |
| Convolution kernel size / channels | 4 / 6,144 |
| Vocabulary size | 151,936 |

Mamba2 has an inner dimension of 4,096 and 32 state heads, each with a head dimension of 128 and a state size of 128. The x and B projections have 1,024 channels each, and the C projection has 4,096, giving 6,144 convolution channels in total. With a kernel width of four, our incremental decoder retains three past positions. The resulting convolution state has shape $3 \times 6,144$. Table 8 uses these dimensions to calculate the fixed cache requirement.

### 5.2 Training Data and Sequence Lengths

Across the four stages, we use approximately 15 billion training tokens. For scale, Qwen3 reports approximately 36 trillion pretraining tokens [5], giving a token-count ratio of 0.042%. Our total covers continued training and distillation. It does not measure the compute used for teacher forward passes, student sampling, or comparison runs. We therefore use the ratio to characterize incremental data requirements and report no total compute or monetary cost.

CPT uses approximately 5 billion tokens drawn from English educational text, synthetic knowledge text, Chinese text, code, and mathematics. Figure 5 and Table 3 give the proportions.

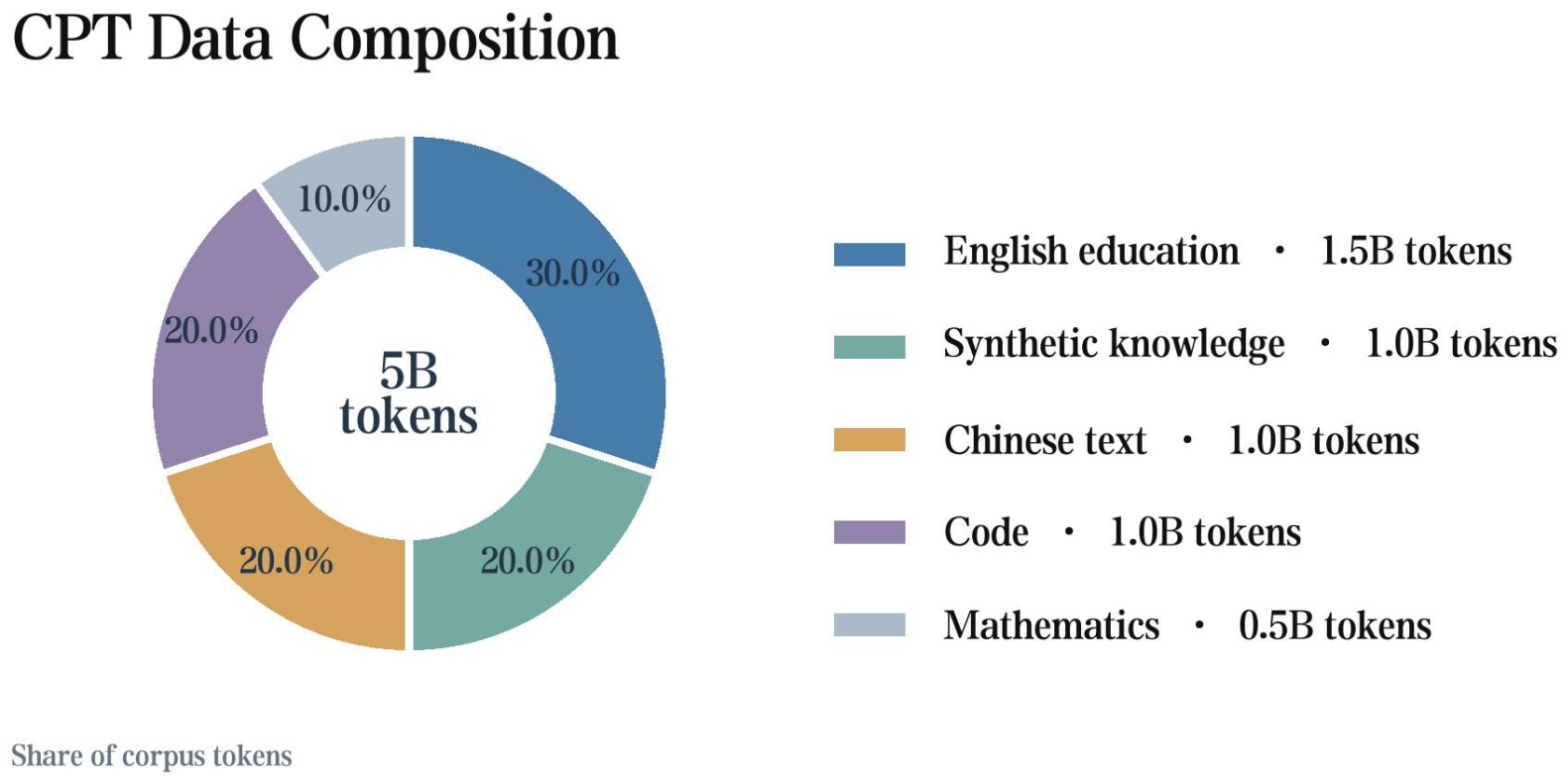

Figure 5. Corpus composition for continued pretraining.

Table 3. Composition of the continued pretraining corpus.

| Corpus | Proportion | Size (tokens) |
| --- | --- | --- |
| English Education Corpus | 30% | 1.5B |
| Synthetic Knowledge Corpus | 20% | 1B |
| Chinese Text Corpus | 20% | 1B |
| Code Corpus | 20% | 1B |
| Math Corpus | 10% | 0.5B |

The SFT data pair questions with reference responses that include reasoning steps and final answers. They cover general long-form text, mathematics, code, and finance. We filter for quality and length, remove duplicates, and exclude examples containing multiple rounds of tool calls.

We order the three SFT rounds by sequence length. The 0–4k, 4k–16k, and 16–24k token ranges contain approximately 500,000, 320,000, and 30,000 examples, respectively (Figure 6 and Table 4).

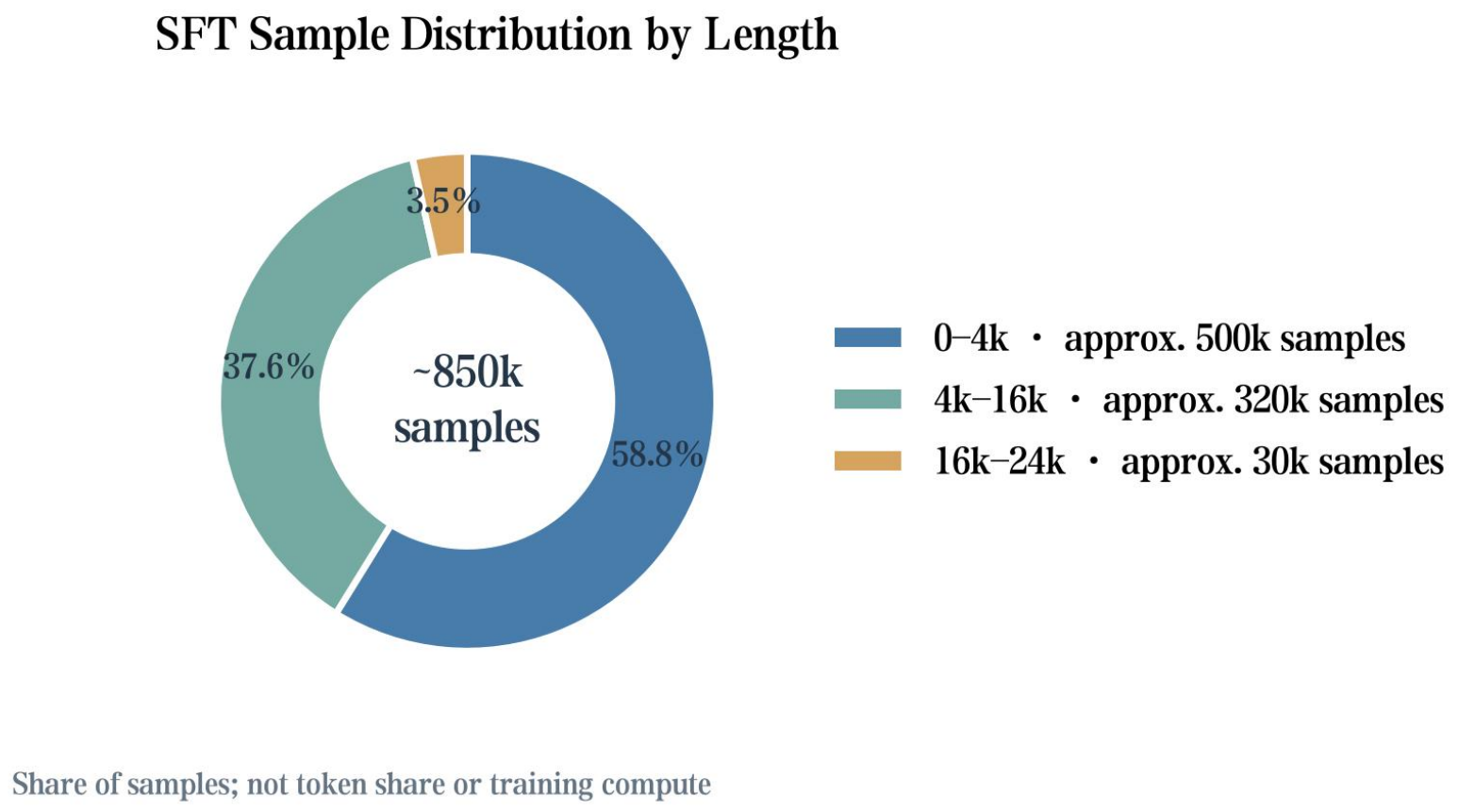

Figure 6. SFT sample distribution by sequence length.

Table 4. Sample counts for the three SFT rounds.

| Round | Sequence Length | Sample Count |
| --- | --- | --- |
| Round 1 | 0–4k | Approx. 500,000 |
| Round 2 | 4k–16k | Approx. 320,000 |
| Round 3 | 16–24k | Approx. 30,000 |

For OPD, we sample approximately 100,000 prompts from SFT-DATASET-V4, with general, mathematics, and code prompts in a 4:3:3 ratio (Figure 7).

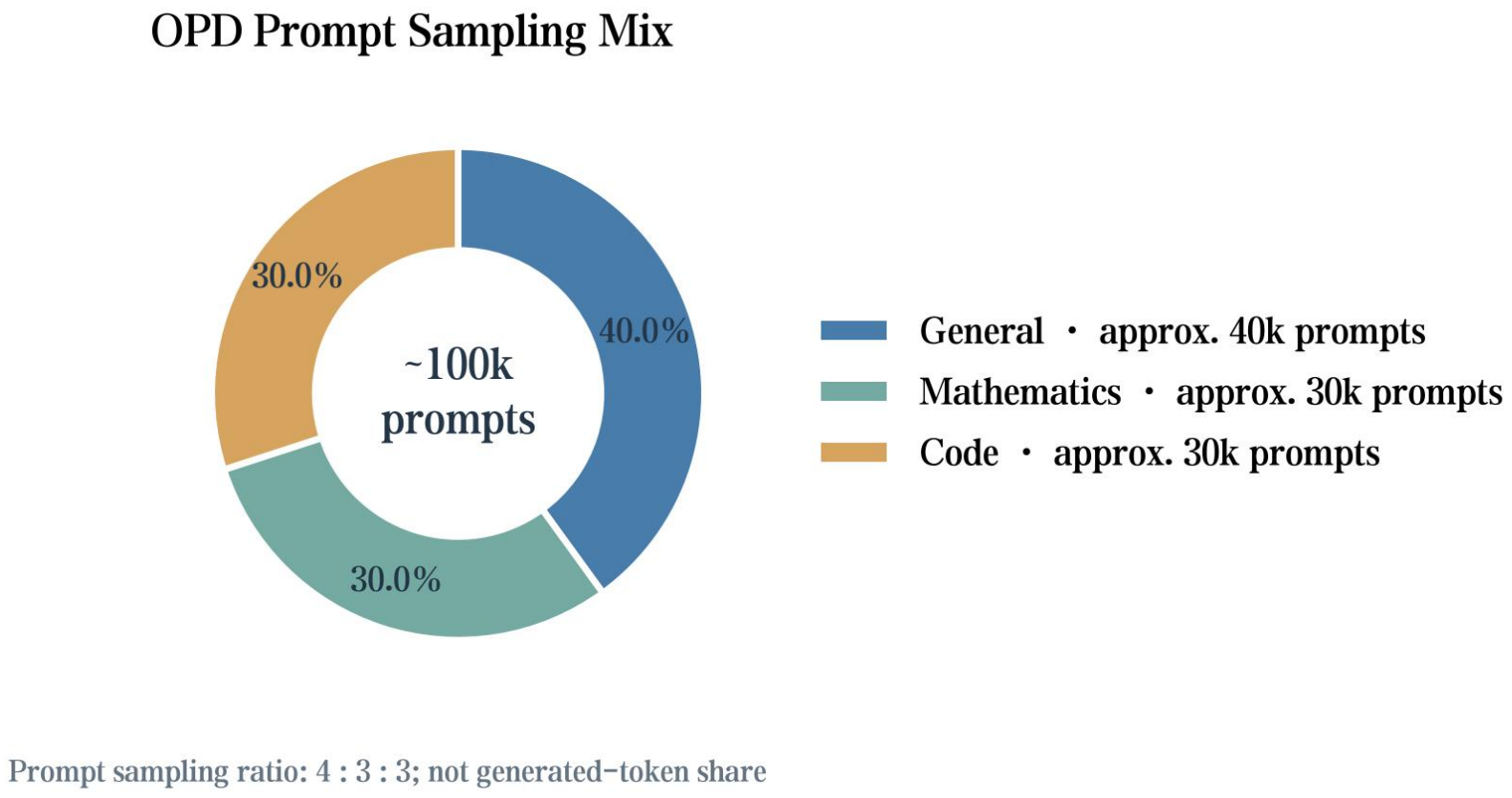

Figure 7. Prompt sampling mix for on-policy distillation.

### 5.3 Stage-Specific Training Settings

During CPT, we freeze a subset of the inherited parameters and focus updates on the new Mamba2 modules. During offline KD, we freeze the output head and train for approximately one epoch on general instruction–response pairs using symmetric JSD ($\beta = 0.5$). Each SFT round uses the examples in its designated length range (Table 4).

For OPD, we run student sampling separately from training and use the original Qwen3-8B as the teacher. We set $\lambda = 1$, so all responses are sampled from the current student, following the sampling convention of GKD [4]. The teacher scores those responses, and the student minimizes symmetric JSD ($\beta = 0.5$) over valid response positions.

### 5.4 Communication Payload

For batch size $B$ and sequence length $T$, the full logits have shape $B \times T \times V$, where $V$ is the vocabulary size. Teacher hidden states have shape $B \times T \times H$, where $H$ is the hidden dimension. At equal precision and for the same token positions, hidden-state transfer therefore uses a fraction $H/V$ of the full-logit payload.

$$Payload(hidden) / Payload(logits) = H / V = 4096 / 151936 \approx 2.70\%$$

Table 5. Raw BF16 transfer payloads for the Qwen3-8B teacher.

| Item | Full-logit Transfer | Hidden-state Transfer |
| --- | --- | --- |
| Tensor shape | $B \times T \times 151,936$ | $B \times T \times 4,096$ |
| Values per token | 151,936 | 4,096 |
| BF16 payload per token | 296.75 KiB | 8 KiB |
| Relative raw payload | 100% | Approx. 2.70% |

For the Qwen3-8B teacher in BF16, each token requires 296.75 KiB for full logits and 8 KiB for hidden states (Table 5). The raw payload is thus smaller by a factor of 37.1. Section 6.3 reports measured timings, which also depend on scheduling and overlap between computation and communication.

# 6 Experimental Results

## 6.1 Evaluation Protocol and Benchmark Recovery

We evaluate mathematical reasoning on GSM8K [9] and general knowledge on MMLU-Redux [10]. For MMLU-Redux, we use an internally adapted evaluation protocol for both the hybrid model and the Qwen3-8B baseline. The resulting scores are directly comparable only within this report. Tables 6 and 7 report single-run scores. We do not report run-to-run variation or specify the prompt templates, sampling settings, and answer-parsing rules.

Table 6. Benchmark performance of the converted model and the original Qwen3-8B.

| Model | GSM8K | MMLU-Redux |
| --- | --- | --- |
| Qwen3-8B | 95.83 | 92.80 |
| Qwen3-Hybrid-Mamba2-8B | 93.48 | 90.70 |

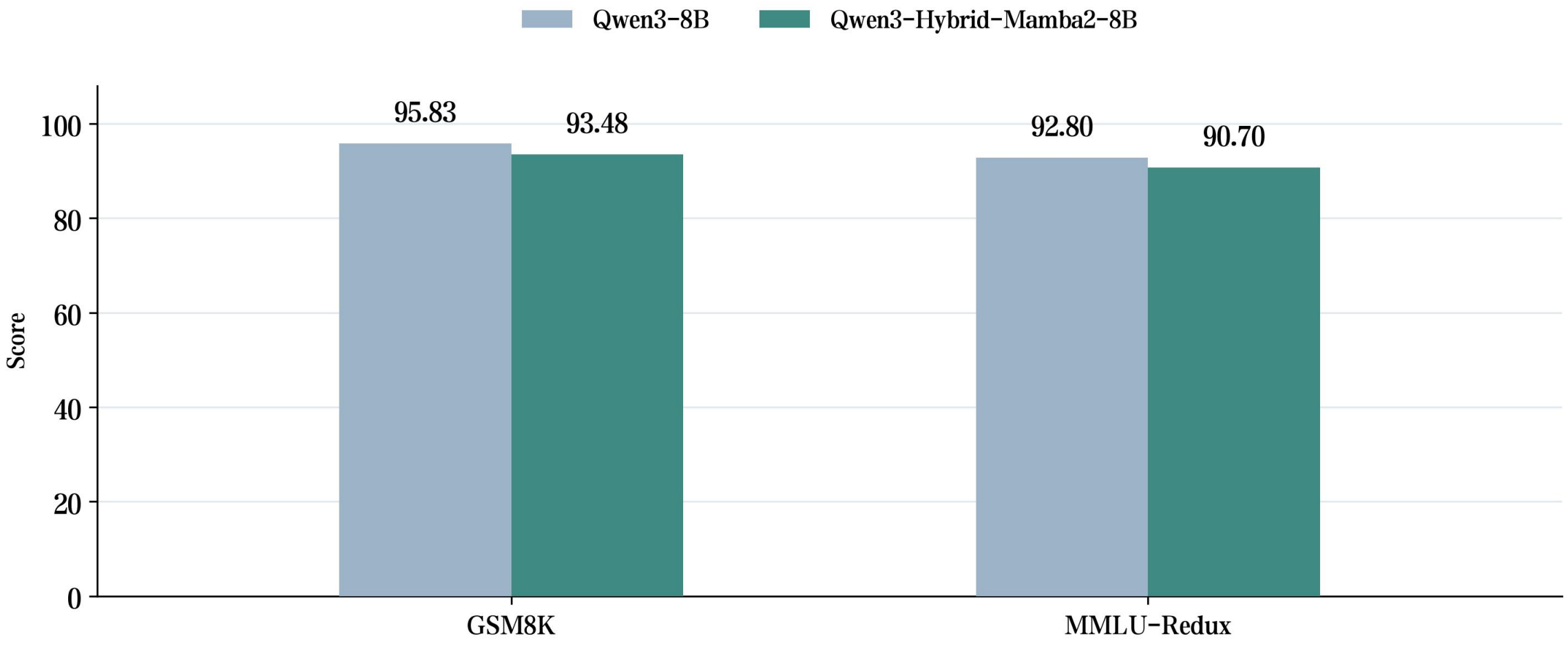

Figure 8. Benchmark scores of the original and converted models.

The hybrid model finishes 2.35 points below Qwen3-8B on GSM8K and 2.10 points below it on MMLU-Redux (Figure 8). These scores correspond to 97.5% and 97.7% of the respective baseline scores.

Table 7. Checkpoint scores along the main training pipeline.

| Checkpoint | GSM8K | MMLU-Redux |
|---|---|---|
| After offline GKD | 84.84 | 68.20 |
| After multi-round SFT | 89.08 | 76.70 |
| After OPD (final checkpoint) | 93.48 | 90.70 |
| Original Qwen3-8B | 95.83 | 92.80 |

Table 7 traces this recovery across checkpoints. GSM8K rises from 84.84 after offline KD to 89.08 after SFT and 93.48 after OPD. MMLU-Redux rises from 68.20 to 76.70 and then to 90.70, with its largest increase in the OPD stage. These sequential measurements do not isolate the contribution of any one stage.

Section 6.5 gives the training curves and intermediate evaluations for individual stages.

## 6.2 Inference Cache Requirements

With eight KV heads, a head dimension of 128, and two bytes per BF16 value, each attention layer stores 4 KiB of keys and values per cached token. Reducing the number of attention layers from 36 to 19 lowers the KV cache from 144 to 76 KiB per token, a 47.2% reduction. The hybrid decoder also maintains a fixed state for each of its 17 Mamba2 layers.

We calculate tensor sizes for a single request with tensor-parallel degree one (TP = 1), BF16 KV and Mamba2 states, and no prefix reuse. Let $L$ denote the number of cached tokens. One KiB is 1,024 bytes and one MiB is 1,048,576 bytes.

$$KV(L) = 2 \times N_{attn} \times L \times N_{kv} \times D_{head} \times s$$

The factor of two accounts for keys and values. Here $N_{attn}$ is the number of attention layers, $N_{kv} = 8$ is the number of KV heads, $D_{head} = 128$ is the head dimension, and $s = 2$ is the number of bytes per value.

Table 8. Fixed Mamba2 states per request at BF16 and TP=1.

| Cache Component | Per-layer Shape | BF16 Size per Layer | 17-layer Total |
|---|---|---|---|
| SSM state | 32 × 128 × 128 | 1 MiB | 17 MiB |
| Convolution history | 3 × 6,144 | 36 KiB | 612 KiB |
| Combined fixed states | SSM + convolution | 1,060 KiB | 17.60 MiB |

Each Mamba2 layer stores a state-space model (SSM) state of shape $32 \times 128 \times 128$ and a convolution history of shape $3 \times 6{,}144$. The latter retains the three previous positions for a width-four kernel. Together, the fixed states across all 17 layers occupy 18,452,480 bytes, or 17.60 MiB (Table 8).

$$Cache_{original}(L) = 144 \times L\ KiB$$

$$Cache_{hybrid}(L) = 76 \times L\ KiB + 18{,}020\ KiB$$

Table 9. Per-request cache usage at two cached sequence lengths.

| Cached Tokens | Original Qwen3-8B | Hybrid Model incl. Fixed States | Cache Reduction |
| --- | --- | --- | --- |
| 1,024 | 144.0 MiB | 93.6 MiB | 35.0% |
| 8,192 | 1,152.0 MiB | 625.6 MiB | 45.7% |

At 1,024 cached tokens, total cache use falls from 144.0 to 93.6 MiB per request. At 8,192 tokens it falls from 1,152.0 to 625.6 MiB (Table 9). The fixed state accounts for a smaller share of the hybrid cache as the sequence grows.

The two models have the same cache memory footprint at $L = 18,020 / (144 - 76) = 265$ tokens. Below this length, the hybrid cache is larger. Above it, the hybrid saves memory, with savings approaching 47.2% as $L$ increases. For equal-length requests with independent states, cache capacity scales with the request count. The calculation excludes model weights, memory management, and other runtime costs. We did not measure end-to-end decoding latency, throughput, or long-context task performance.

## 6.3 Distillation Training Efficiency

Table 10. Training-step and inter-device transfer time.

| Implementation | Time per Step | Inter-device Transfer Time |
| --- | --- | --- |
| Full-logit Transfer | 394.8 s | 181 s |
| Top-K Logit Transfer | 43.6 s | 16.20 s |
| Hidden-state Transfer | 9.3 s | 0.75 s |

At the same global batch size and sequence length, transferring hidden states reduces the measured time per distillation step from 394.8 s to 9.3 s, a 42.5-fold speedup (Table 10). Measured inter-device transfer time falls from 181 s to 0.75 s, a factor of approximately 241.

The timing ratios exceed the 37.1-fold reduction in raw payload because measured times also reflect implementation differences in serialization, scheduling, and communication overlap. The top-k variant sends only a subset of the logits and therefore changes the supervision signal. Table 10 compares these particular implementations under the reported conditions.

## 6.4 Training Configuration Comparisons

Tables 11–14 summarize runs that varied the distillation weight, teacher, SFT sequence length, or subsequent training. Starting checkpoints, data volumes, and stage settings vary across tables. The 4k–16k row in Table 13 is the same SFT checkpoint reported in Table 7. Throughout, “final checkpoint” refers to the checkpoint at the end of the main OPD run scoring 93.48 on GSM8K and 90.70 on MMLU-Redux.

### Distillation weight

Table 11. OPD results with different distribution weights.

| Beta (teacher/student distribution weighting) | GSM8K | MMLU-Redux |
|---|---|---|
| beta = 0.5, JSD (final checkpoint) | 93.48 | 90.70 |
| beta = 0.7 | 88.17 | 85.20 |
| beta = 0.3 | 87.87 | 86.56 |

Table 11 varies $\beta$ in the weighted JSD objective from Section 4.2 while holding the other recorded settings fixed. The symmetric choice ($\beta = 0.5$) scores highest on both benchmarks among the three values tested. Each setting has one recorded result.

### Teacher and starting checkpoint

Table 12. Teacher configurations and OPD continuation.

| Teacher Model | Training Setup | GSM8K | MMLU-Redux | Notes |
|---|---|---|---|---|
| Qwen3-8B | Multi-round SFT model → OPD (final checkpoint) | 93.48 | 90.70 | — |
| Qwen3-30B (record label) | Multi-round SFT model → OPD | 86.79 | 84.69 | — |
| Qwen3-32B | Multi-round SFT model → OPD | 87.34 | 83.56 | — |
| Qwen3-8B | Final checkpoint → OPD | 91.20 | 89.40 | — |
| Qwen3-32B | Final checkpoint → OPD | 49.70 | 40.82 | Abnormal loss increase |

Starting from the SFT checkpoint, the Qwen3-8B teacher yields higher scores on both benchmarks than either larger teacher in Table 12. Further OPD from the final checkpoint lowers both scores. The continuation run with the Qwen3-32B teacher also shows an unusual increase in training loss.

### SFT sequence length

Table 13. Historical results by SFT length setting.

| Length Setting | GSM8K | MATH | MMLU-Redux |
|---|---|---|---|
| 0–4k | 72.40 | 68.40 | 76.41 |
| 4k–16k | 89.08 | 79.80 | 76.70 |
| 16–24k | 85.14 | 80.40 | 72.57 |

Relative to the 4k–16k checkpoint, the 16–24k checkpoint scores higher on MATH but lower on GSM8K and MMLU-Redux (Table 13). The example counts and content also vary across length ranges, limiting what these results show about sequence length alone.

### Training data and stage order

Table 14. Distilled-data SFT and additional OPD runs.

| Training Data | Training Setup | GSM8K | MMLU-Redux |
| --- | --- | --- | --- |
| SFT-DATASET-V4 (expanded data) | Final checkpoint → SFT → OPD | 84.0 | 83.28 |
| SFT-DATASET-V4 (distilled responses) | Final checkpoint → SFT (early training) | 90.67 | 88.15 |
| SFT-DATASET-V4 (distilled responses) | Final checkpoint → SFT (late training) | 92.04 | 89.39 |
| SFT-DATASET-V4 (distilled responses) | Final checkpoint → SFT (lower learning rate) | 91.66 | 90.52 |
| SFT-DATASET-V4 (distilled responses) | Above SFT model → OPD (early training) | 88.80 | 87.58 |
| SFT-DATASET-V4 (distilled responses) | Above SFT model → OPD (late training) | 89.00 | 86.67 |

For the distilled-response runs in Table 14, Qwen3-8B generated answers to general-purpose OPD prompts. Between the early and late SFT checkpoints, GSM8K rose from 90.67 to 92.04 and MMLU-Redux from 88.15 to 89.39. Additional OPD, an expanded dataset, and a lower learning rate each yielded scores below those of the final checkpoint on both benchmarks.

## 6.5 Training Dynamics and Intermediate Evaluations

### 6.5.1 Continued Pretraining

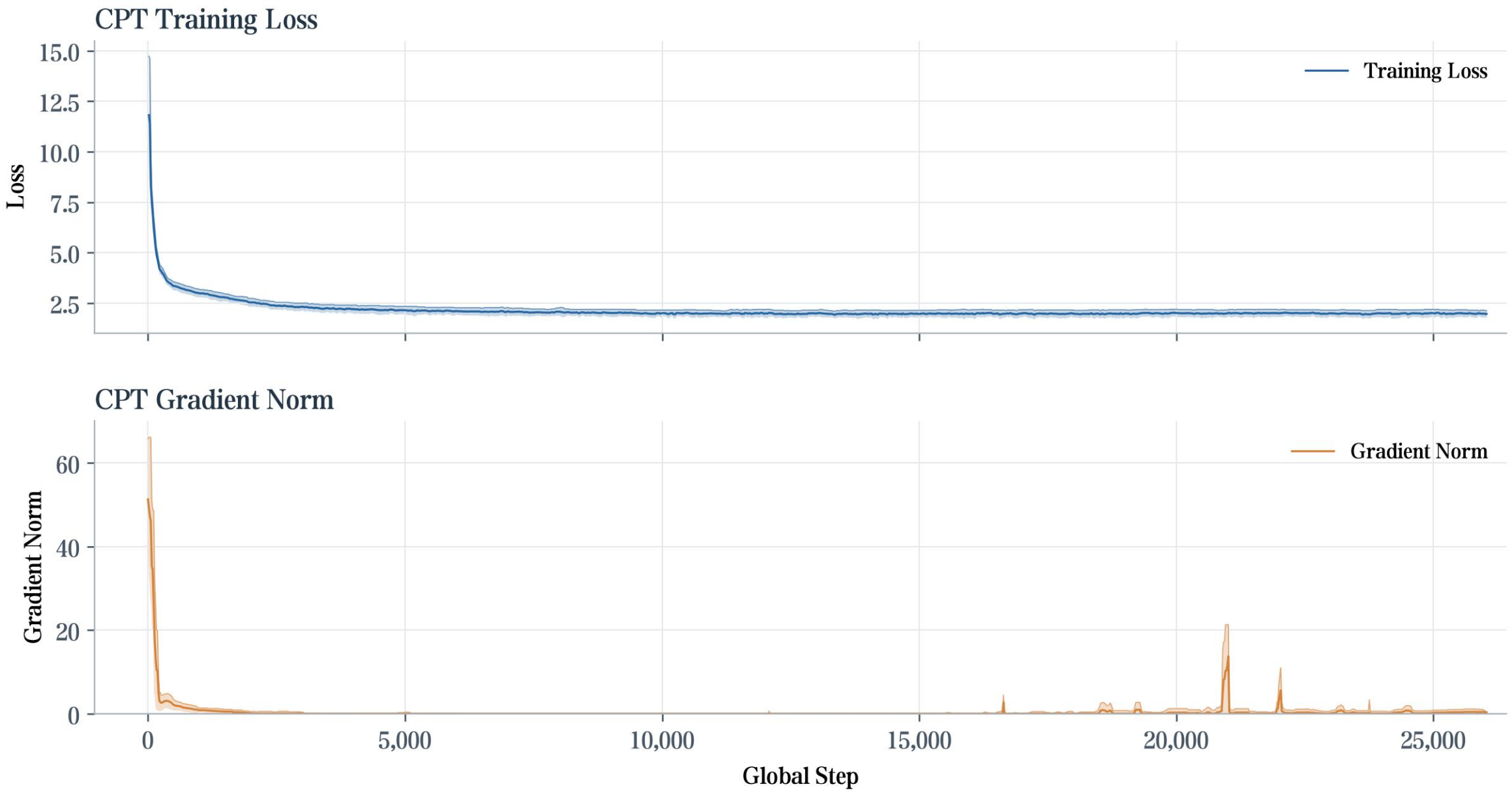

Figure 9. Loss and gradient norm during continued pretraining.

Loss and gradient norm fall rapidly early in CPT, then level off with occasional spikes (Figure 9). The high initial values may reflect adaptation of the newly initialized Mamba2 parameters. We did not investigate individual spikes or their relation to gradient clipping or learning rate changes. At the end of CPT, the model scores 35.03 on GSM8K, the only benchmark recorded at this stage.

### 6.5.2 Offline Knowledge Distillation

Figure 10 shows the offline KD loss and gradient norm. Table 15 reports benchmark scores halfway through and at the end of the epoch.

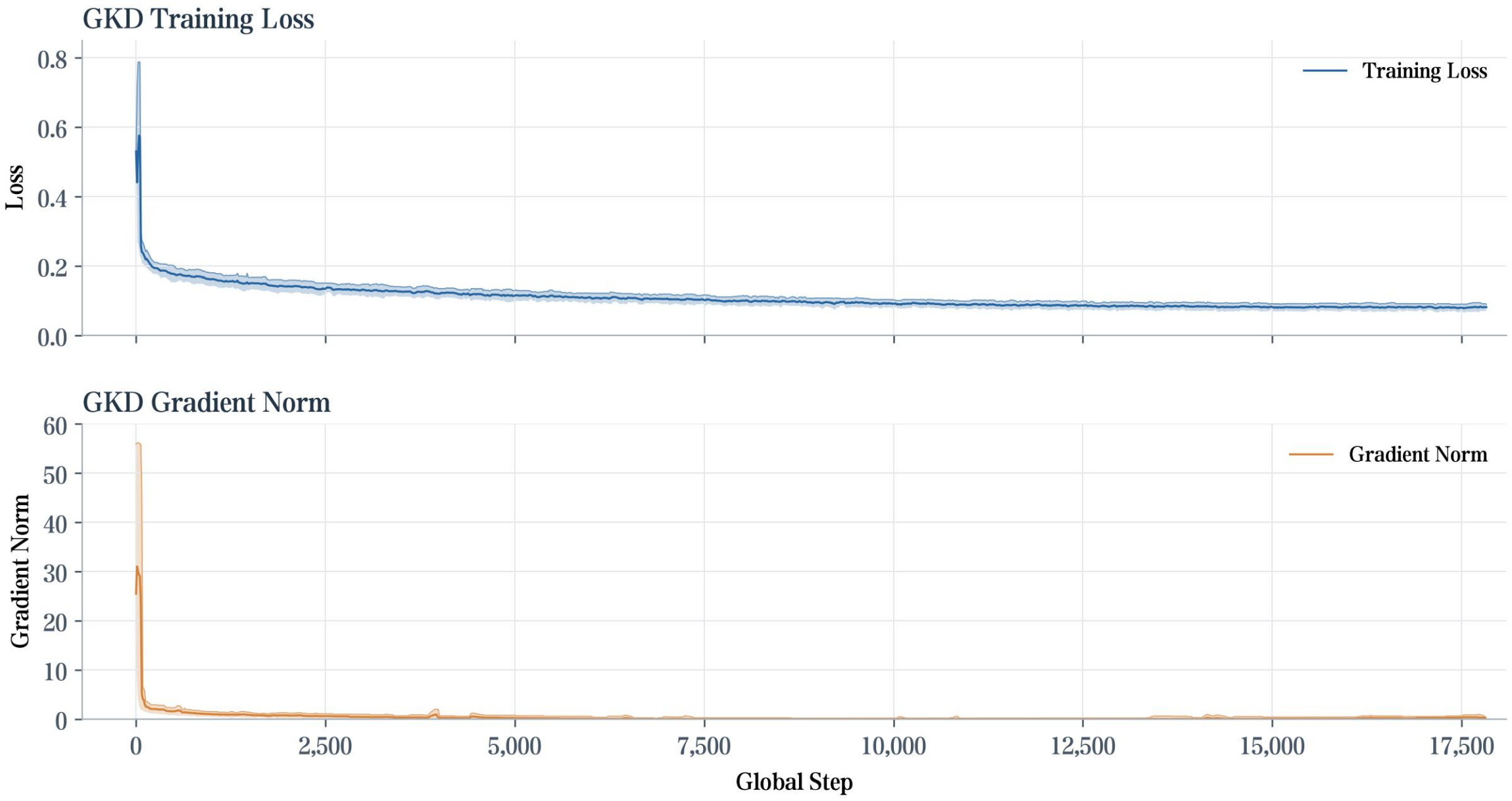

Figure 10. Loss and gradient norm during offline distillation.

Table 15. Intermediate evaluation after offline distillation.

| Model or Stage | GSM8K | MATH | MMLU-Redux |
| --- | --- | --- | --- |
| Qwen3-8B | 95.83 | 96.8 | 92.80 |
| GKD (0.5 epoch) | 82.79 | 56.4 | 66.33 |
| GKD (1 epoch) | 84.84 | 61.2 | 68.2 |

Between the 0.5-epoch and 1-epoch checkpoints, GSM8K improves from 82.79 to 84.84, MATH from 56.40 to 61.20, and MMLU-Redux from 66.33 to 68.20.

### 6.5.3 On-Policy Distillation

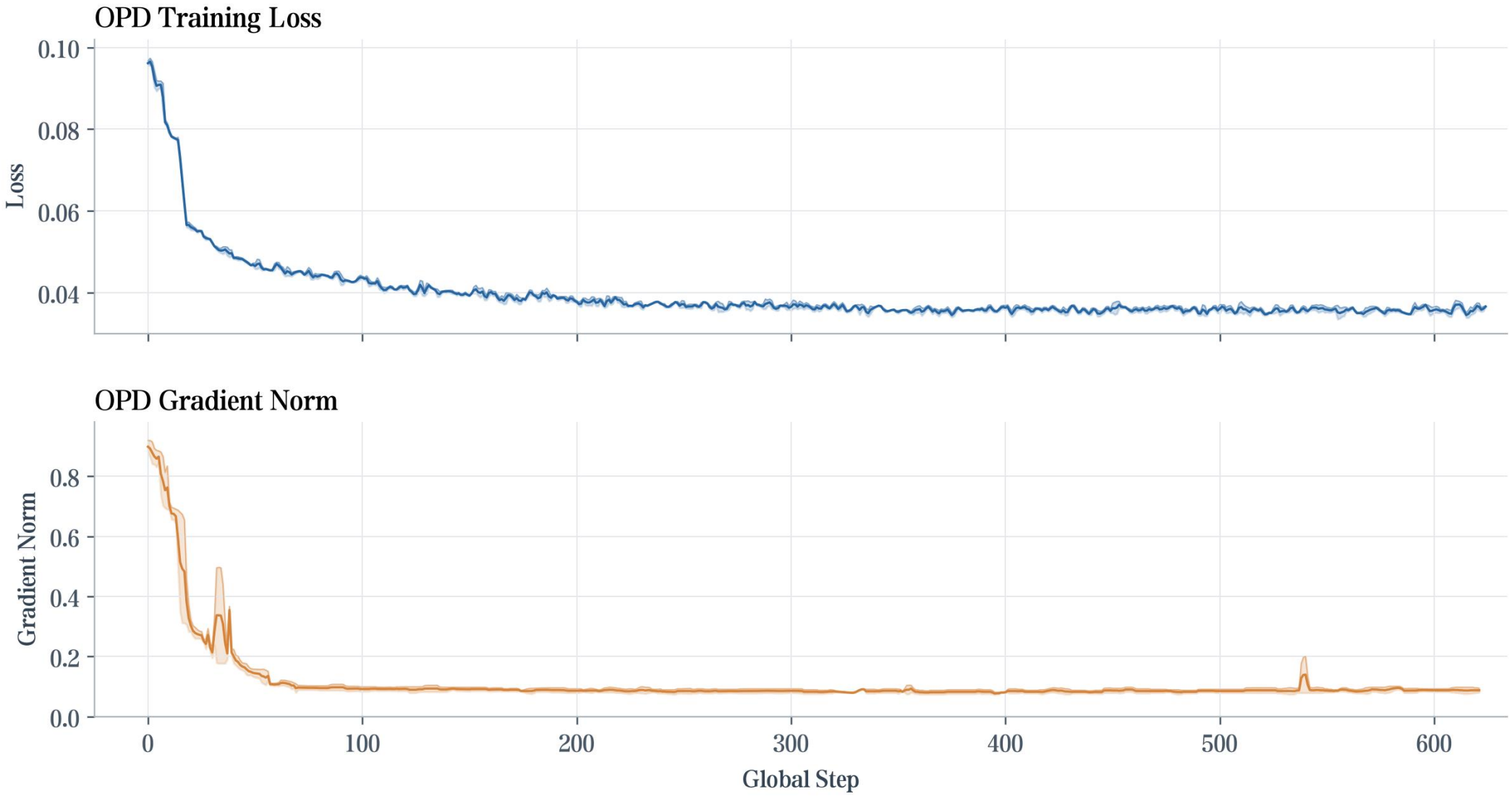

Figure 11. Loss and gradient norm during on-policy distillation.

OPD loss falls from approximately 0.10 to 0.036 (Figure 11). The gradient norm also declines overall, with several late spikes. These curves track optimization. Section 6.1 reports the separate benchmark evaluations used to assess the final checkpoint.

## 6.6 Scope and Limitations

**Evaluation scope.** Our evidence for performance recovery comes from single evaluations on two short-context benchmarks. Long-context comprehension and retrieval, length extrapolation, code generation, and tool use remain untested. The MMLU-Redux comparison uses the internal protocol described in Section 6.1.

**Cache capacity and efficiency.** Section 6.2 gives BF16 tensor sizes under explicit decoding assumptions. The fixed Mamba2 state makes the hybrid cache larger below 265 tokens. Actual deployment memory, latency, and throughput require separate measurements. Likewise, Section 6.3 measures individual distillation steps for implementations with different communication paths and, for top-k transfer, a different supervision signal.

**Experimental design.** The historical runs in Section 6.4 start from different checkpoints. We did not independently vary the replacement ratio, layer placement, or initialization, or perform ablations by removing individual training stages. The results characterize the configuration tested here. The report does not provide an exhaustive weight mapping, training configuration, or description of the execution environment.

# 7 Conclusion

We introduced Hybrid-Recast and applied it to Qwen3-8B, reusing pretrained weights and adapting a GQA–Mamba2 decoder in four stages. With approximately 15 billion additional training tokens, the resulting model retains 97.5% of the baseline GSM8K score and 97.7% of the baseline MMLU-Redux score under our evaluation protocol.

Replacing 17 attention modules reduces per-request BF16 cache memory usage by 35.0% at 1,024 cached tokens and 45.7% at 8,192, including all fixed Mamba2 states. During distillation, transferring teacher hidden states preserves full-vocabulary supervision and reduces both communication time and measured time per step.

Among the distillation weights tested, symmetric JSD gives the highest scores on both benchmarks. Larger teachers and additional training did not improve on the main checkpoint in the recorded runs. Taken together, the experiments document one route from a pretrained Transformer to a hybrid decoder with lower cache requirements and close-to-baseline scores on the two tasks evaluated.

## Acknowledgments

We sincerely thank Jiajing Zhang, Shuai Yuan, and Xingshan Zeng for their valuable input and support.